\documentclass[letterpaper,10pt,conference]{ieeeconf}

\IEEEoverridecommandlockouts
\usepackage{amsmath}
\usepackage{amssymb}
\usepackage{mathtools}
\usepackage{graphicx}
\usepackage{booktabs}
\usepackage{multirow}
\usepackage{array}
\usepackage{makecell}
\usepackage{float}
\usepackage[caption=false,font=footnotesize]{subfig}
\usepackage{xcolor}
\usepackage{cite}
\usepackage{url}
\usepackage{balance}
\usepackage[hidelinks]{hyperref}

\floatstyle{ruled}
\newfloat{algorithm}{tbp}{loa}
\floatname{algorithm}{Algorithm}

\newcommand{\method}{Choquet-IABP}

\newcommand{\behslack}{D_{\mathrm{adm}}^{C}}
\newcommand{\dynres}{D_{\mathrm{dyn}}}
\newcommand{\projdist}{D_{\mathrm{proj}}}

\title{Beyond Physical Feasibility: Choquet-Calibrated 
Behavioral Admissibility for Constrained Diffusion Planning}

\author{Sheng Liu$^{1,2,3,*}$, Yanhao Huang$^{4,*}$, Heng Zhang$^{5}$, Jinrong Yang$^{6}$, Fan Ye$^{2}$, and Xiaocong Li$^{1,\dagger}$%
\thanks{*These authors contributed equally.}%
\thanks{$^{1}$Sheng Liu and Xiaocong Li are with the College of Information Science and Technology and Zhejiang Key Laboratory of Industrial Intelligence and Digital Twin, Eastern Institute of Technology, Ningbo 315200, China.}%
\thanks{$^{2}$Sheng Liu and Fan Ye are with the Department of Embodied Intelligence and AI Systems, Shanghai Innovation Institute, Shanghai, China.}%
\thanks{$^{3}$Sheng Liu is with Karlsruhe Institute of Technology, Karlsruhe, Germany.}%
\thanks{$^{4}$Yanhao Huang is with the Lab for Uncertainty in Data and Decision Making (LUCID), University of Nottingham, UK.}%
\thanks{$^{5}$Heng Zhang is with the Department of Mechanical Engineering, Carnegie Mellon University, Pittsburgh, PA 15213, USA.}%
\thanks{$^{6}$Jinrong Yang is with CVTE Research Institute, Guangzhou, China.}%
\thanks{Corresponding author: Xiaocong Li (email: xiaocongli@eitech.edu.cn).}
}

\begin{document}
\maketitle
\thispagestyle{empty}
\pagestyle{empty}

\begin{abstract}
Diffusion planners capture multimodal robot behaviors, but their generated trajectories may violate constraints introduced after training. Physical projection can enforce these constraints but may also move a trajectory away from all demonstrated strategies. We study this \emph{feasible-but-implausible} failure mode and propose Choquet-Calibrated \textbf{I}nformation \textbf{A}ggregation for \textbf{B}ehavioral \textbf{P}rojection (Choquet-IABP), a test-time framework that requires no retraining of the diffusion planner. The method separates operational feasibility from behavioral admissibility. For each behavior mode, six normalized signals describe diffusion-prior support, route compatibility, goal progress, clearance, smoothness, and temporal consistency. A Sugeno-$\lambda$ Choquet fuzzy integral captures non-additive interactions among these signals. Split-conformal calibration then sets a data-driven admissibility threshold for each mode. At execution, mode-conditioned lexicographic projection sequentially minimizes behavioral violation, dynamics mismatch, and deviation from the original proposal. Physical-only projection and a safe stop provide fallbacks. On the D3IL benchmark, \method{} achieves high performance across four unseen constraint settings, improving all behavioral diagnostics and reducing constraint violations. On D3IL-Pushing, it also increases normalized behavior entropy from $0.55$ to $0.80$ relative to physical projection. A conflict stress test further shows that the method exposes incompatibility when no demonstrated behavior mode remains feasible.
\end{abstract}


\section{Introduction}
\label{sec:intro}

Diffusion models are expressive priors for robot trajectories and actions~\cite{ho2020denoising,chi2025diffusion,janner2022planning}. They can represent several valid strategies for the same task. This makes them well suited to imitation learning with multimodal demonstrations. However, a learned prior does not guarantee compliance with constraints introduced after training. A sampled trajectory may collide with newly introduced obstacles. Existing methods address this problem through training-time conditioning, guided denoising, or post-sampling optimization~\cite{kondo2024cgd,carvalho2025motion,ye2024tfg,römer2025diffusionpredictivecontrolconstraints}.

Physical projection provides a modular way to impose new operational
constraints on samples from a frozen diffusion planner \cite{römer2025diffusionpredictivecontrolconstraints,christopher2024constrained}. Yet physical feasibility alone is not sufficient. Projection can move a proposal away from every demonstrated strategy while satisfying all hard constraints. The corrected trajectory may take an unsupported route, stall before reaching the goal, or oscillate between behavior modes \cite{giannone2023aligning,li2026hardflowhardconstrainedsamplingflowmatching,jung2025joint}. We call this the \emph{feasible-but-implausible} failure mode. Addressing this failure mode requires distinguishing operational feasibility from behavioral compatibility with demonstrations.

We refer to this second notion as \emph{behavioral admissibility}. It cannot be described by trajectory likelihood alone. Prior energy and route membership measure compatibility with demonstrations. Goal progress, clearance, and smoothness capture task utility and trajectory quality. Temporal consistency discourages rapid switching between behavior modes. These signals also interact. For example, smoothness should not compensate for a route that is unsupported by every demonstrated strategy. We therefore treat the signals as complementary evidence and combine them using a non-additive aggregation rule.

\begin{figure*}[t]
\centering
\includegraphics[width=0.88\textwidth]{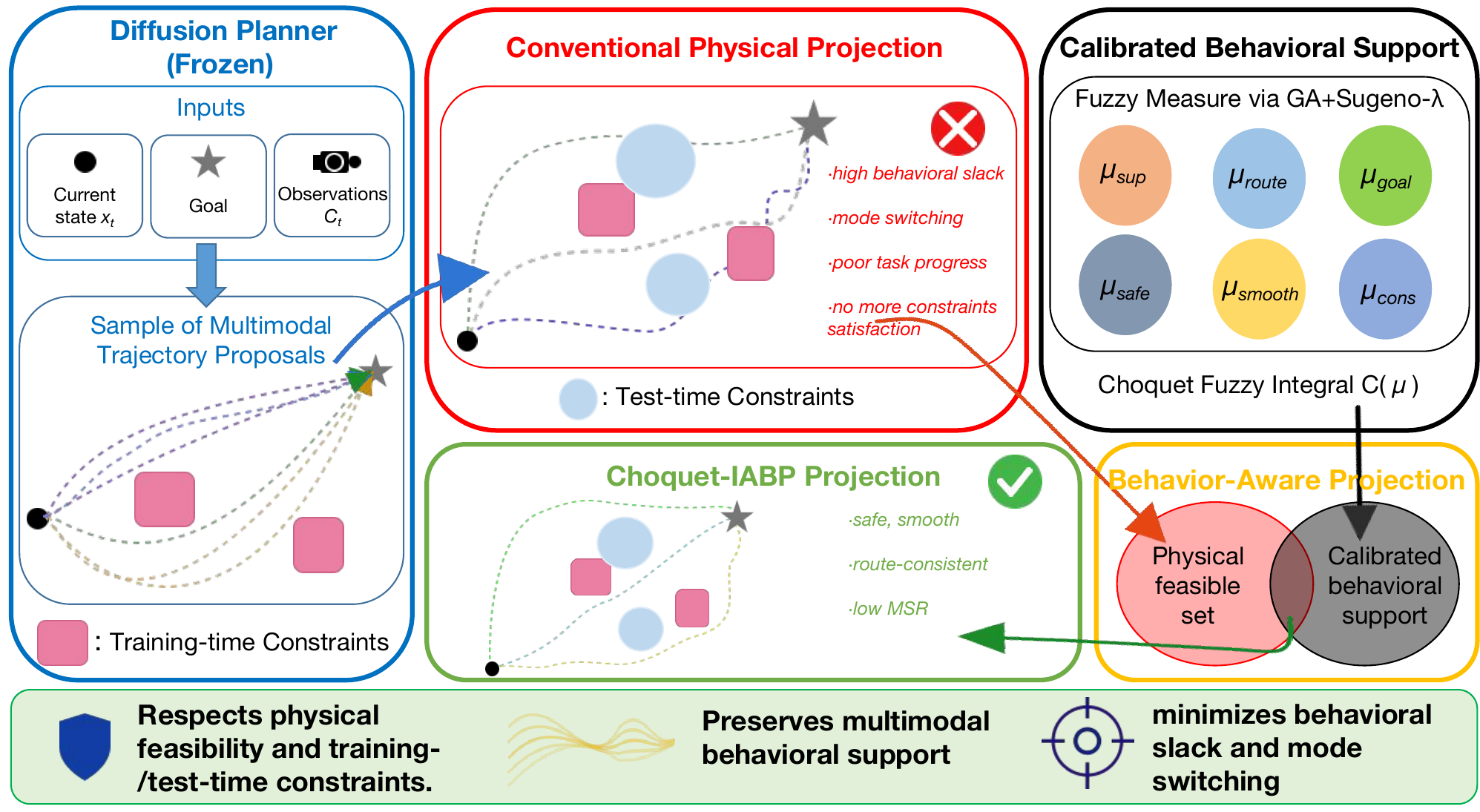}
\caption{Overview of \method. A frozen diffusion planner generates multimodal trajectory proposals. Offline demonstrations define behavior modes, criterion normalizers, a Choquet measure, and mode-wise admissibility thresholds. Online projection enforces new operational constraints while preserving a demonstrated behavior mode when possible. Behavioral slack and dynamics residuals expose conflicts between the two requirements.}
\label{fig:pipeline}
\end{figure*}
Figure.~\ref{fig:pipeline} summarizes the proposed Choquet-Calibrated \textbf{I}nformation \textbf{A}ggregation for \textbf{B}ehavioral \textbf{P}rojection (Choquet-IABP), a test-time framework that separates operational feasibility from behavioral admissibility. For each behavior mode, the Choquet fuzzy integral based on the Sugeno-$\lambda$ fuzzy measure combines six normalized criteria~\cite{Sugeno1977FM,Murofushi1989ChoquetFI}. A non-additive fuzzy measure allows the Choquet integral to capture complementarity and redundancy among criteria. Held-out demonstrations set a mode-wise threshold through split-conformal calibration~\cite{angelopoulos2021gentle}. Its finite-sample guarantee requires exchangeability. Since new deployment constraints may violate this assumption, we use the threshold as a calibrated reference for behavioral deviation.

At execution, the diffusion planner remains frozen. We retain the most compatible behavior modes for each proposal and solve a separate projection problem for each proposal--mode pair. The optimization follows a lexicographic order. It first minimizes behavioral violation, then dynamics mismatch, and finally intervention from the original proposal. This order avoids manually balancing these objectives with penalty weights. If no behavior-aware solution is found, the controller invokes physical-only projection. A prevalidated safe stop is used if physical projection also fails.

We evaluate \method{} on the D3IL benchmark \cite{jia2024towards} with unseen deployment constraints. On D3IL-Avoiding, it achieves SafeSucc values between $0.83$ and $0.99$ across four constraint settings. Our method also reduces route distance, diffusion energy, and mode switching. On D3IL-Pushing, \method{} improves SafeSucc from $0.68$ to $0.83$ relative to physical projection. It reduces the mean number of violating steps from $2.41$ to $0.72$ and the mode-switching rate from $0.34$ to $0.15$. Normalized behavior entropy increases from $0.55$ to $0.80$, showing that the performance improvement is achieved without sacrificing behavioral diversity. In the behavior-conflict stress test, the method activates its physical-only fallback in $73\%$ of the evaluated episodes while retaining a SafeSucc of $0.79$.

Our contributions are threefold:
\begin{itemize}
\item We formalize \emph{feasible-but-implausible} projection and separate hard operational feasibility from demonstration-based behavioral admissibility.

\item We construct a mode-wise admissibility set from six normalized signals. A Sugeno-$\lambda$ Choquet fuzzy integral captures their interactions, while split-conformal calibration provides a data-driven threshold for each mode.

\item We propose mode-conditioned lexicographic projection with bounded dynamics mismatch and safety-first fallbacks. Experiments on D3IL demonstrate improved safe success, behavioral consistency, and multimodal behavior retention under unseen constraints.

\end{itemize}

\section{Related Work}
\label{sec:related_work}

\subsection{Diffusion Priors and Constrained Generative Planning}

Diffusion policies model multimodal trajectory and action distributions. They have been applied to planning, manipulation, and offline control~\cite{janner2022planning,chi2025diffusion,xian2023chaineddiffuser,li2023hierarchical,he2023diffusion,hegde2023generating}. However, a learned diffusion prior does not guarantee compliance with constraints introduced after training.

Existing approaches impose constraints at different stages. Training- and sampling-time methods use physics-informed objectives or modify intermediate denoising samples through task and constraint gradients~\cite{bastek2025physics,yuan2023physdiff,kondo2024cgd,carvalho2025motion,ye2024tfg}. Other methods incorporate barrier functions or dynamics models into generation~\cite{xiao2023safediffuser,gadginmath2025dynamics,mishra2025eb}. Post-sampling approaches instead project generated trajectories onto a feasible set or refine them through trajectory optimization~\cite{römer2025diffusionpredictivecontrolconstraints,bouvier2025ddat,liangsimultaneous,giannone2023aligning,christopher2024constrained,gadginmath2025dynamics}. Recent methods combine model-free priors with model-based modules or extend constraint enforcement to flow matching~\cite{jung2025joint,huang2025sadflowerflowmatchingsafe}. HardFlow, for example, couples flow-matching generation with trajectory optimization to enforce hard path and terminal constraints~\cite{li2026hardflowhardconstrainedsamplingflowmatching}.

These methods primarily target physical or dynamical admissibility. Our question is complementary: after a trajectory becomes feasible, does it still follow a demonstrated behavior? \method{} keeps the diffusion planner frozen and evaluates the corrected trajectory against mode-wise behavioral-admissibility sets. It preserves a demonstrated mode when possible and exposes the conflict when no such mode remains compatible with the operational constraints. This layer can also be applied after a constrained sampler because it complements, rather than replaces, physical constraint handling.

\subsection{Non-additive Aggregation and Calibration}

Weighted averages cannot model interactions among criteria, while OWA captures rank-dependent importance but not criterion-specific interactions~\cite{Yager1988OWA}. The Choquet fuzzy integral assigns importance to criterion subsets and can therefore represent complementarity and redundancy~\cite{Sugeno1977FM,Murofushi1989ChoquetFI}. Its fuzzy measure can be identified from data through optimization or learning~\cite{Li2013example,Anderson2018ChI-QP,Islam2020FI}. Split-conformal calibration serves a separate role by setting an acceptance threshold from held-out scores~\cite{angelopoulos2021gentle}. In \method{}, these two components turn heterogeneous behavioral evidence into a calibrated, mode-wise admissibility set for constrained diffusion projection.

\section{Preliminaries}
\label{sec:preliminaries}

We briefly introduce the trajectory diffusion model and the Choquet fuzzy integral used in our framework.

\paragraph{Trajectory diffusion}
We use a conditional DDPM as the trajectory prior~\cite{ho2020denoising}.
Let ${\beta_\ell}*{\ell=1}^{L}$ be the variance schedule, let
$\alpha*\ell=1-\beta_\ell$, and define
$\bar{\alpha}*\ell=\prod*{s=1}^{\ell}\alpha_s$.
For a normalized trajectory $\tau$, the forward process is
\begin{equation}
z_\ell
=\sqrt{\bar{\alpha}*\ell},\tau
+
\sqrt{1-\bar{\alpha}*\ell},\xi,
\qquad
\xi\sim\mathcal{N}(0,I).
\label{eq:forward_diffusion}
\end{equation}
The noise predictor $\epsilon_\theta$ is trained with
\begin{equation}
\mathcal{L}_{\mathrm{diff}}(\theta)
=\mathbb{E}*{\tau,c,\ell,\xi}
\left[
\left|
\xi-\epsilon*\theta(z_\ell,\ell,c)
\right|_2^2
\right],
\label{eq:diff_loss}
\end{equation}
where $c$ denotes the task condition. At inference, the reverse process generates normalized trajectory proposals. We map each proposal back to physical state--action units before projection.

\paragraph{Choquet fuzzy integral}
Let $\mathcal{I}={1,\ldots,m}$ index the criteria. A fuzzy measure
$\nu:2^{\mathcal{I}}\to[0,1]$ satisfies
$\nu(\emptyset)=0$, $\nu(\mathcal{I})=1$, and
$\nu(A)\leq\nu(B)$ whenever $A\subseteq B$.
For $v\in[0,1]^m$, let $\pi$ order its entries such that
$v_{\pi(1)}\geq\cdots\geq v_{\pi(m)}$.
Define $A_i={\pi(1),\ldots,\pi(i)}$ and $A_0=\emptyset$.
The discrete Choquet fuzzy integral is
\begin{equation}
C_\nu(v)
=\sum_{i=1}^{m}
v_{\pi(i)}
\left[
\nu(A_i)-\nu(A_{i-1})
\right].
\label{eq:choquet_integral}
\end{equation}
If $\nu$ is additive, $C_\nu$ reduces to a weighted sum. A non-additive measure captures complementarity and redundancy among criteria.

% Compile-safe Method section for inclusion in the main manuscript.
% The root file should load amsmath, amssymb, and mathtools, and define:
% \newcommand{\method}{Choquet-IABP}
% \newcommand{\dynres}{D_{\mathrm{dyn}}}
% \newcommand{\projdist}{D_{\mathrm{proj}}}

\section{Method}
\label{sec:method}

\method{} wraps a frozen diffusion planner with an offline behavioral model and an online projection step. Offline, demonstrations define behavior modes, criterion normalizers, fuzzy measures, and calibration thresholds. Online, each proposal is projected onto the operationally feasible set while preserving a demonstrated behavior mode when possible.

\subsection{Operational and Behavioral Sets}

Let $x_t\in\mathbb{R}^{n_x}$ and $u_t\in\mathbb{R}^{n_u}$. At control step $t$, the planner samples $B$ horizon-$H$ proposals conditioned on context $c_t$. Proposal $b$ is denoted by $y^{(b)}$, and a decision trajectory is
$\tau=(x_0,u_0,\ldots,x_{H-1},u_{H-1},x_H)$.
We separate the operational set $\mathcal{F}_t^\delta$ from the calibrated behavioral-admissibility set $\widehat{\mathcal A}_t(c_t)$. Their intersection may be empty, which is exposed through behavioral slack.

Using locally linearized dynamics
$x_{h+1}=A_hx_h+B_hu_h+a_h+r_h$, we define
\begin{align}
\mathcal{F}_t^\delta=\Big\{(\tau,r):~
&x_0=x_t,\notag\\
&x_{h+1}=A_hx_h+B_hu_h+a_h+r_h,\notag\\
&x_h\in\bar{\mathcal X}_{t,h},~~u_h\in\mathcal U_{t,h},\notag\\
&g_j(x_h,u_h)\leq0,~~\|r_h\|_2\leq\bar r_\delta,
~~\forall h,j\Big\}.
\label{eq:operational_set}
\end{align}
Here, $\bar{\mathcal X}_{t,h}$ and $\mathcal U_{t,h}$ are the state and action sets, $g_j$ encodes deployment constraints, and $r_h$ is the local dynamics residual.
The residual bound is calibrated from held-out trajectories. Let
$e_h^i=x_{h+1}^i-(A_hx_h^i+B_hu_h^i+a_h)$,
$R_i=\max_h\|e_h^i\|_2$, and
$k_r=\lceil(n_r+1)(1-\delta)\rceil$. If
$R_{(1)}\leq\cdots\leq R_{(n_r)}$, then
\begin{equation}
\bar r_\delta=
\begin{cases}
R_{(k_r)}, & k_r\leq n_r,\\
+\infty, & k_r=n_r+1.
\end{cases}
\label{eq:residual_conformal_bound}
\end{equation}
Under trajectory-level exchangeability, this bound has marginal coverage of at least $1-\delta$ for the maximum residual of a new trajectory. It does not certify the unknown dynamics under arbitrary shift. We also report
$\dynres(\tau,r)=\sum_{h=0}^{H-1}\|r_h\|_2^2$
as a separate model-mismatch diagnostic.

\subsection{Behavior Modes and Evidence}

Let $\mathcal D=\biguplus_{z=1}^{M}\mathcal D_z$ be demonstrations partitioned into $M$ behavior modes. Each task-space path is resampled at $K$ progress points. With $p_k(\tau)$ denoting the end-effector position at point $k$, we use
\begin{equation}
d_\phi(\tau_i,\tau_j)=
\left(\frac{1}{K}\sum_{k=1}^{K}
\|p_k(\tau_i)-p_k(\tau_j)\|_2^2\right)^{1/2}.
\label{eq:trajectory_distance}
\end{equation}
Mode $z$ is represented by its medoid
\begin{equation}
\rho_z=\arg\min_{\tau_i\in\mathcal D_z}
\sum_{\tau_j\in\mathcal D_z}d_\phi(\tau_i,\tau_j).
\label{eq:mode_medoid}
\end{equation}

For trajectory $\tau$ and mode $z$, the six behavioral criteria are
$g_{\mathrm{sup}}=-E_\theta(\tau,c_t)$,
$g_{\mathrm{route},z}=-d_\phi(\tau,\rho_z)$,
$g_{\mathrm{goal}}=-d_{\mathrm{goal}}(\tau)$,
$g_{\mathrm{safe}}=d_{\min}(\tau,\mathcal O)$,
$g_{\mathrm{smooth}}=-\sum_{h=0}^{H-2}\|u_{h+1}-u_h\|_2^2$,
$g_{\mathrm{cons},z}=-d_\phi(\rho_z,\rho_{z_{\mathrm{prev}}})$.
Here, $d_{\mathrm{goal}}$ is the task-specific terminal goal error and $d_{\min}$ is the minimum robot--obstacle or object--obstacle clearance. The consistency term is set to its maximum when no previous mode exists. The frozen diffusion support energy is
\begin{equation}
E_\theta(\tau,c_t)=
\mathbb E_{\ell,\xi}\!\left[
\left\|\xi-\epsilon_\theta\!\left(
\sqrt{\bar\alpha_\ell}\tau+
\sqrt{1-\bar\alpha_\ell}\xi,\ell,c_t
\right)\right\|_2^2\right],
\label{eq:diffusion_support_energy}
\end{equation}
where the noise levels and samples are fixed within each optimization call.

We normalize each criterion using a continuous empirical quantile map fitted to the training split. Let $a_{z,i}^{(j)}$ be its distinct sorted values and let $r_j$ be the average empirical rank at the $j$th value. We define
\begin{equation}
\widetilde F_{z,i}(g)=
\operatorname{LinInterp}\!\left(
g;\left\{\left(a_{z,i}^{(j)},\frac{r_j}{N_z+1}\right)\right\}_{j=1}^{J}
\right),
\label{eq:piecewise_quantile_map}
\end{equation}
with constant extrapolation outside the boundary knots, and set
\begin{equation}
\mu_{z,i}(\tau,c_t)=
\widetilde F_{z,i}\!\left(g_i(\tau,c_t,z)\right).
\label{eq:percentile_normalization}
\end{equation}
The resulting signals measure demonstration compatibility, task progress, clearance, smoothness, and temporal consistency. They define admissibility evidence rather than a probability density.

\subsection{Choquet Admissibility and Calibration}

Let $\boldsymbol\mu_z\in[0,1]^6$ collect the normalized evidence. The mode score uses the discrete Choquet fuzzy integral:
\begin{equation}
B_z(\tau,c_t)=C_{\nu_z}(\boldsymbol\mu_z).
\label{eq:choquet_integral_main}
\end{equation}
We use a Sugeno-$\lambda$ measure. For singleton densities
$w_{z,i}=\nu_z(\{i\})$, $i=1,\ldots,6$,
\begin{align}
\nu_z(A)
&=\frac{\prod_{i\in A}(1+\lambda_z w_{z,i})-1}{\lambda_z},\notag\\
\prod_{i=1}^{6}(1+\lambda_z w_{z,i})
&=1+\lambda_z.
\label{eq:sugeno_lambda_main}
\end{align}
The additive limit is recovered at $\lambda_z=0$. This parameterization requires estimating only six singleton densities, with all remaining fuzzy-measure values determined by the Sugeno-$\lambda$ measure. The densities are selected on validation rollouts; calibration and test data are not used.

For the $n_z$ held-out demonstrations of mode $z$, define
$s_i^z=1-B_z(\tau^i,c^i)$ and sort them as
$s_{(1)}^z\leq\cdots\leq s_{(n_z)}^z$. With
$k_z=\lceil(n_z+1)(1-\alpha)\rceil$,
\begin{align}
\widehat q_{1-\alpha,z}&=
\begin{cases}
s_{(k_z)}^z, & k_z\leq n_z,\\
+\infty, & k_z=n_z+1,
\end{cases}\notag\\
\theta_{\alpha,z}&=1-\widehat q_{1-\alpha,z},\notag\\
\widehat{\mathcal A}_{z,1-\alpha}(c_t)
&=\{\tau:B_z(\tau,c_t)\geq\theta_{\alpha,z}\}.
\label{eq:conformal_threshold}
\end{align}
The overall behavioral-admissibility set is
$\widehat{\mathcal A}_t(c_t)=\bigcup_{z=1}^{M}\widehat{\mathcal A}_{z,1-\alpha}(c_t)$.
Under within-mode exchangeability, each mode-wise set contains a new demonstration from that mode with marginal probability at least $1-\alpha$. Deployment constraints may break exchangeability, so $\theta_{\alpha,z}$ is used as a calibrated reference rather than a coverage guarantee for projected trajectories.

\subsection{Mode-Conditioned Lexicographic Projection}

For proposal $y^{(b)}$, define
$m_z^{(b)}=B_z(y^{(b)},c_t)-\theta_{\alpha,z}$.
We retain the $K_{\mathrm{mode}}$ modes with the largest margins. For each retained pair $(b,z)$, the first stage minimizes behavioral violation:
\begin{align}
\eta_{b,z}^{\star}=\min_{\tau,r,\eta}~~&\eta\\
\text{s.t.}~~&(\tau,r)\in\mathcal F_t^\delta,\notag\\
&B_z(\tau,c_t)+\eta\geq\theta_{\alpha,z},~~\eta\geq0.
\label{eq:lex_stage1}
\end{align}
The second stage minimizes model mismatch while preserving the optimal slack:
\begin{align}
d_{b,z}^{\star}=\min_{\tau,r,\eta}~~&\dynres(\tau,r)\\
\text{s.t.}~~&\text{constraints in~\eqref{eq:lex_stage1}},\notag\\
&\eta\leq\eta_{b,z}^{\star}+\varepsilon_\eta.
\label{eq:lex_stage2}
\end{align}
The final stage minimizes intervention:
\begin{align}
\tau_{b,z}^{\star}=\arg\min_{\tau,r,\eta}~~&
\projdist(\tau,y^{(b)})\\
\text{s.t.}~~&\text{constraints in~\eqref{eq:lex_stage1}},\notag\\
&\eta\leq\eta_{b,z}^{\star}+\varepsilon_\eta,\notag\\
&\dynres(\tau,r)\leq d_{b,z}^{\star}+\varepsilon_r,
\label{eq:lex_stage3}
\end{align}
where
$\projdist(\tau,y)=(\tau-y)^\top W(\tau-y)$ and $W\succeq0$.
Across proposals and modes, we choose the feasible solution with the lexicographically smallest tuple
\begin{equation}
\left(
\eta_{b,z}^{\star},~d_{b,z}^{\star},~
\projdist(\tau_{b,z}^{\star},y^{(b)})
\right).
\label{eq:lex_selection}
\end{equation}
Thus, no coefficient trades behavioral violation against model mismatch or intervention. Hard operational constraints hold at every stage.

A mode-conditioned solution is considered numerically valid only if the solver converges and a post-solve check confirms that all constraints are satisfied within $\varepsilon_{\mathrm{feas}}$. Among the numerically valid proposal--mode pairs, let $(b^\star,z^\star)$ denote the pair selected by~\eqref{eq:lex_selection}, and define
$\eta_{\min}=\eta_{b^\star,z^\star}^{\star}$.
If $\eta_{\min}\leq\varepsilon_{\mathrm{conf}}$, we execute
$\tau_{b^\star,z^\star}^{\star}$. Otherwise, every numerically valid retained pair requires behavioral relaxation. We record a behavior--constraint conflict and invoke physical-only projection. If no mode-conditioned solve is numerically valid, we invoke the same fallback but record numerical failure rather than behavioral conflict. We set $\varepsilon_{\mathrm{conf}}=\varepsilon_{\mathrm{feas}}$ in all experiments:
\begin{align}
(\tau_{\mathrm{phys}}^{\star},r_{\mathrm{phys}}^{\star},
b_{\mathrm{phys}}^{\star})
\in\arg\min_{b,\tau,r}~~&\projdist(\tau,y^{(b)})\\
\text{s.t.}~~&b\in\{1,\ldots,B\},\notag\\
&(\tau,r)\in\mathcal F_t^\delta.
\label{eq:physical_fallback}
\end{align}
If physical-only projection also fails, the controller executes a prevalidated safe stop. In receding-horizon control, only the first action is executed before replanning and updating
$z_{\mathrm{prev}}$.

\section{Experiments}
\label{sec:experiments}

We evaluate four questions:
\textbf{Q1:} Are multiple behavioral criteria necessary?
\textbf{Q2:} Does non-additive aggregation improve over standard
aggregation rules?
\textbf{Q3:} Does Choquet-IABP improve execution under unseen constraints?
\textbf{Q4:} Does the effect transfer from planar avoidance to object
manipulation?

\begin{figure}[t]
    \centering
    \subfloat[D3IL-Avoiding.\label{fig:robot}]{\includegraphics[width=0.34\columnwidth]{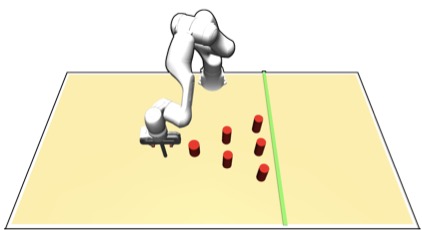}}
    \hfill
    \subfloat[Four unseen constraints.\label{fig:constraints}]{\includegraphics[width=0.60\columnwidth]{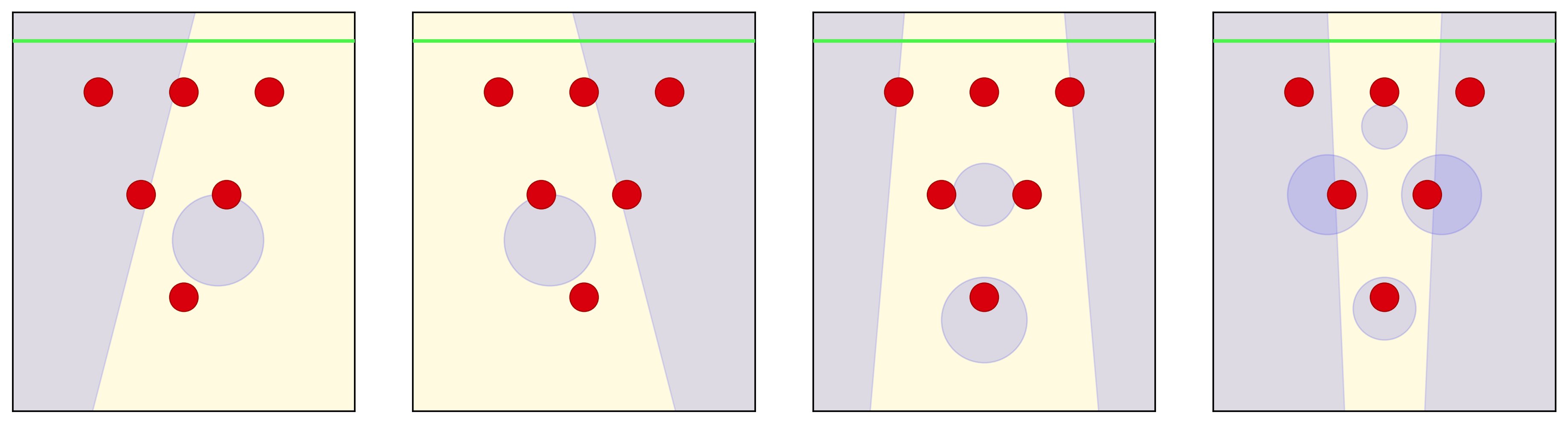}}
    \caption{Primary benchmark and deployment-time constraints.}
    \label{fig:setup}
\end{figure}

\subsection{Experimental Setup}

\paragraph{D3IL-Avoiding}
We use the D3IL-Avoiding task~\cite{jia2024towards}, where a 7-DoF robot moves its end effector to a goal while avoiding six obstacles and the demonstrations contain 24 successful route modes. The original benchmark contains 96 demonstrations across 24 route modes; we augment it using the same task specification and data-collection protocol, resulting in 960 demonstrations in total, with 40 demonstrations per mode.

At deployment we introduce the four circular/half-space settings in Fig.~\ref{fig:constraints}; none appears during training or calibration. The Diffuser-style 1D U-Net~\cite{janner2022planning} uses $L=20$ denoising steps, proposal batch $B=4$, horizon $H=8$, and a 200-step episode limit. SLSQP solves the nonlinear programs~\cite{virtanen2020scipy}. The online solver retains $K_{\rm mode}=2$ modes per proposal and uses lexicographic tolerances $\varepsilon_\eta=10^{-4}$ and
$\varepsilon_r=10^{-4}\max(1,d^\star_{b,z})$, together with a numerical feasibility tolerance $\varepsilon_{\rm feas}=10^{-5}$. These tolerances accommodate only numerical error between lexicographic stages and are not tuned as performance trade-off coefficients.

We use $\alpha=0.10$ for behavioral
calibration and $\delta=0.05$ for the bounded dynamics-residual set. Thus, $\alpha$ controls the nominal behavioral-reference miscoverage, whereas $\delta$ controls the nominal residual-budget miscoverage.

The criterion normalizers are implemented as the continuous piecewise-linear maps in~\eqref{eq:piecewise_quantile_map}, rather than staircase empirical CDFs. Within each nonlinear solve, the diffusion noise levels and Gaussian samples used to evaluate $E_\theta$ are fixed, making the behavioral objective deterministic during that solve. The diffusion-model parameters remain frozen, while gradients of $E_\theta$ with respect to the trajectory input are obtained by automatic differentiation.

We jointly optimize the mode-wise Sugeno densities using a genetic algorithm on validation rollouts (population 50, at most 100 generations, mutation 0.2, crossover 0.1). Its validation objective is
$J_{\rm val}=(\mathrm{SafeSucc})_{\rm val}
-\gamma_{\rm adm}(D^C_{\rm adm})_{\rm val}
-\gamma_{\rm msr}\mathrm{MSR}_{\rm val}$,
with $\gamma_{\rm adm}=1$ and $\gamma_{\rm msr}=0.25$.
We report mean and standard deviation over five seeds. On Avoiding, each seed contains 100 trials per constraint setting. The repeated-rollout protocol used for Pushing is described in Sec.~\ref{sec:pushing}. All experiments were conducted on a workstation equipped with a single NVIDIA GeForce RTX 4090 GPU with 24~GB of memory.
 
\paragraph{Baselines and metrics}
We compare Diffuser~\cite{janner2022planning}, gradient
Guidance~\cite{carvalho2025motion}, SafeDiffuser~
\cite{xiao2023safediffuser}, Post-Processing~
\cite{giannone2023aligning,power2023sampling}, Model-Free
Projection~\cite{romer2024safe}, and DPCC~
\cite{römer2025diffusionpredictivecontrolconstraints}. Physical Projection denotes
the fallback problem in~\eqref{eq:physical_fallback} without
a behavioral constraint. All projection-based methods receive
the same proposals, local dynamics model, and deployment
constraints.

SafeSucc requires goal completion without an executed-step
constraint violation. \#Vio is the mean number of violating
control steps per episode. For post-hoc comparison across
methods, we define
\begin{equation}
\behslack(\tau,c_t)
=
\min_z
\left[\theta_{\alpha,z}-B_z(\tau,c_t)\right]_+.
\label{eq:evaluation_slack}
\end{equation}
AdmRate is the fraction of plans satisfying
$\behslack(\tau,c_t)\leq\varepsilon_{\rm feas}$.
We also report mode-switching rate (MSR), nearest-route
distance $\min_z d_\phi(\tau,\rho_z)$, projection distortion,
and diffusion energy.

\subsection{Ablations on D3IL-Avoiding}
\paragraph{Multi-criteria support}
To answer \textbf{Q1}, Table~\ref{tab:single_criterion} compares Choquet-IABP with six single-criterion
variants. No individual predicate is sufficient across all settings: prior support need not preserve route structure, route matching need not ensure progress or clearance, and local quality criteria do not capture the multimodal prior. 

\begin{table*}[!t]
\centering

% ================= Left =================
\begin{minipage}[t]{0.49\textwidth}
\centering
\caption{Single-criterion ablation.}
\label{tab:single_criterion}

\footnotesize
\setlength{\tabcolsep}{4pt}
\resizebox{\linewidth}{!}{%
\begin{tabular}{lccccc}
\toprule
Method & SafeSucc $\uparrow$ & \#Vio $\downarrow$
& $\behslack\downarrow$ & AdmRate $\uparrow$ & MSR $\downarrow$ \\
\midrule
Support-IABP     & $0.91_{\pm .04}$ & $0.31_{\pm .08}$ & $0.108_{\pm .025}$ & $0.70_{\pm .05}$ & $0.32_{\pm .06}$ \\
Route-IABP       & $0.92_{\pm .04}$ & $0.29_{\pm .07}$ & $0.096_{\pm .022}$ & $0.73_{\pm .05}$ & $0.25_{\pm .05}$ \\
Goal-IABP        & $0.93_{\pm .03}$ & $0.27_{\pm .07}$ & $0.124_{\pm .028}$ & $0.66_{\pm .06}$ & $0.34_{\pm .06}$ \\
Safety-IABP      & $0.94_{\pm .03}$ & $0.22_{\pm .06}$ & $0.132_{\pm .030}$ & $0.64_{\pm .06}$ & $0.36_{\pm .07}$ \\
Smoothness-IABP  & $0.92_{\pm .04}$ & $0.28_{\pm .07}$ & $0.116_{\pm .026}$ & $0.68_{\pm .05}$ & $0.29_{\pm .05}$ \\
Consistency-IABP & $0.90_{\pm .05}$ & $0.34_{\pm .09}$ & $0.119_{\pm .027}$ & $0.67_{\pm .06}$ & $0.21_{\pm .04}$ \\
Choquet-IABP     & $\mathbf{0.96}_{\pm .03}$ & $\mathbf{0.18}_{\pm .05}$ & $\mathbf{0.052}_{\pm .018}$ & $\mathbf{0.84}_{\pm .04}$ & $\mathbf{0.16}_{\pm .04}$ \\
\bottomrule
\end{tabular}}
\end{minipage}
\hfill
% ================= Right =================
\begin{minipage}[t]{0.49\textwidth}
\centering
\caption{Aggregation-rule comparison.}
\label{tab:aggregation}

\footnotesize
\setlength{\tabcolsep}{3pt}
\renewcommand{\arraystretch}{1.7} 
\resizebox{\linewidth}{!}{%
\begin{tabular}{lcccccc}
\toprule
Method & SafeSucc $\uparrow$ & \#Vio $\downarrow$
& $\behslack\downarrow$ & AdmRate $\uparrow$
& MSR $\downarrow$ & $\projdist\downarrow$ \\
\midrule
Avg-IABP     & $0.94_{\pm .04}$ & $0.24_{\pm .07}$ & $0.126_{\pm .030}$ & $0.71_{\pm .05}$ & $0.34_{\pm .06}$ & $1.68_{\pm .20}$ \\
WA-IABP      & $0.95_{\pm .03}$ & $0.25_{\pm .06}$ & $0.091_{\pm .024}$ & $0.75_{\pm .04}$ & $0.31_{\pm .05}$ & $1.51_{\pm .17}$ \\
OWA-IABP     & $0.95_{\pm .03}$ & $0.20_{\pm .06}$ & $0.087_{\pm .022}$ & $0.76_{\pm .04}$ & $0.23_{\pm .05}$ & $1.46_{\pm .16}$ \\
Choquet-IABP & $\mathbf{0.96}_{\pm .03}$ & $\mathbf{0.18}_{\pm .05}$ & $\mathbf{0.052}_{\pm .018}$ & $\mathbf{0.84}_{\pm .04}$ & $\mathbf{0.16}_{\pm .04}$ & $\mathbf{1.37}_{\pm .15}$ \\
\bottomrule
\end{tabular}}
\end{minipage}

\end{table*}

\paragraph{Aggregation rule}
To answer \textbf{Q2}, all variants in Table~\ref{tab:aggregation} use the same six criteria. Avg-IABP uses their arithmetic mean, while WA-IABP and OWA-IABP use weighted and ordered weighted averages. The WA and OWA weights are nonnegative, sum to one, and are identified using the same GA settings, validation rollouts, and optimization budget as the Choquet densities.
Hence, the variants differ only in their aggregation rule. The Choquet variant gives the best reported performance while modeling non-additive criterion interactions without independently estimating all $2^6-1=63$ fuzzy-measure values.

\subsection{Unseen-Constraint Performance}
\begin{figure*}[t]
    \centering
    \subfloat[Diffuser]{\includegraphics[width=0.128\textwidth]{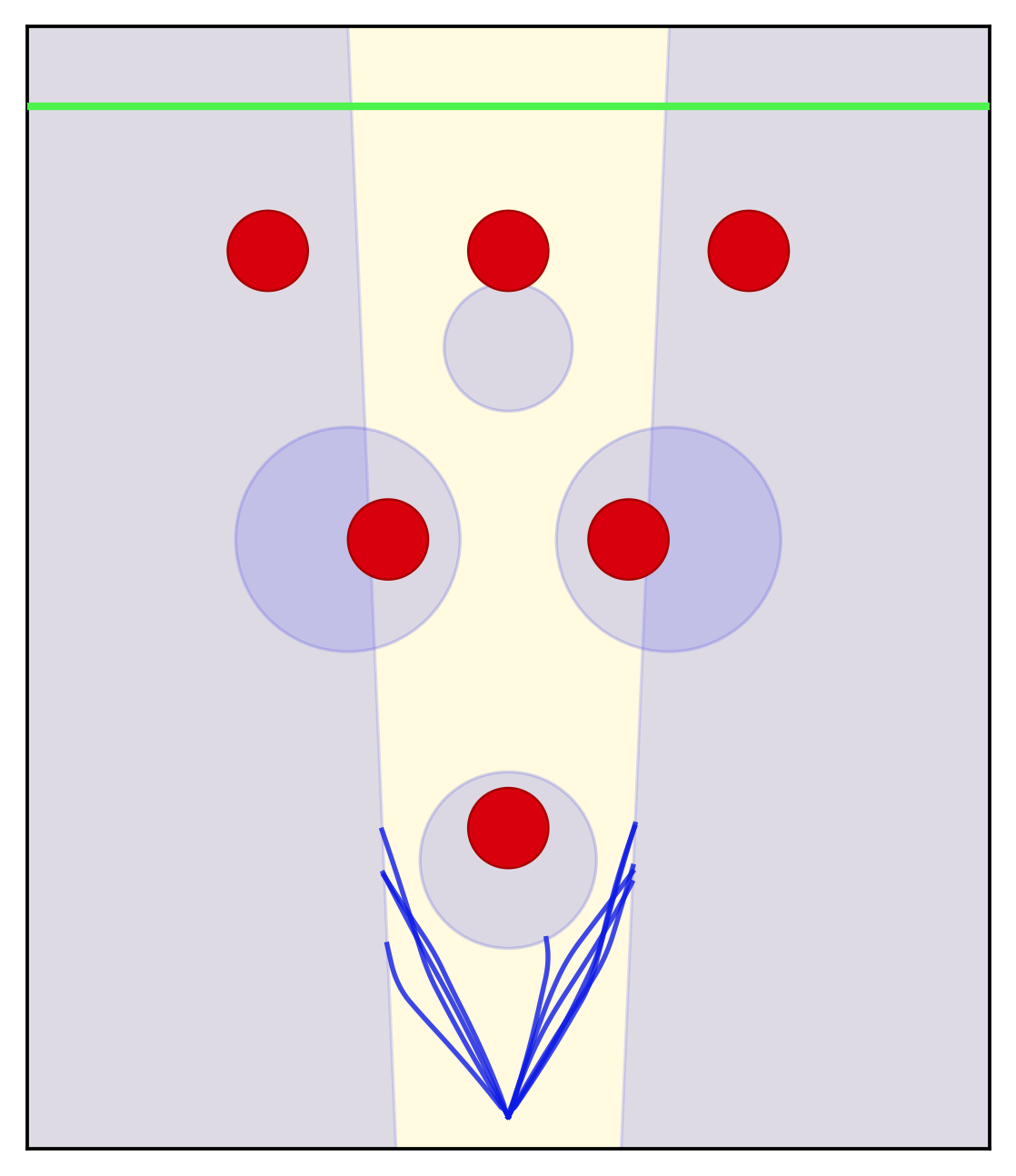}}
    \hfill\subfloat[Guidance]{\includegraphics[width=0.128\textwidth]{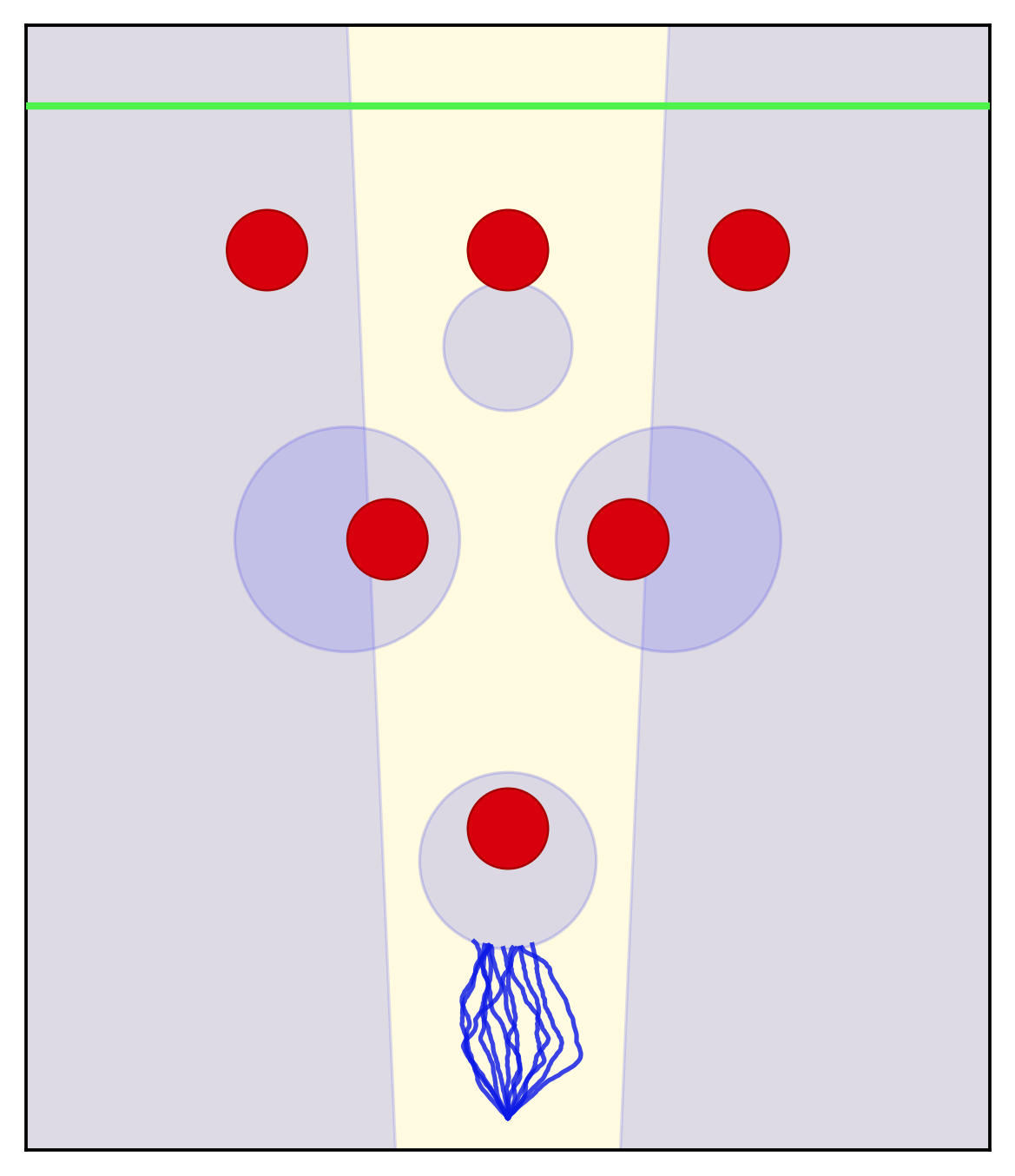}}
    \hfill\subfloat[SafeDiffuser]{\includegraphics[width=0.128\textwidth]{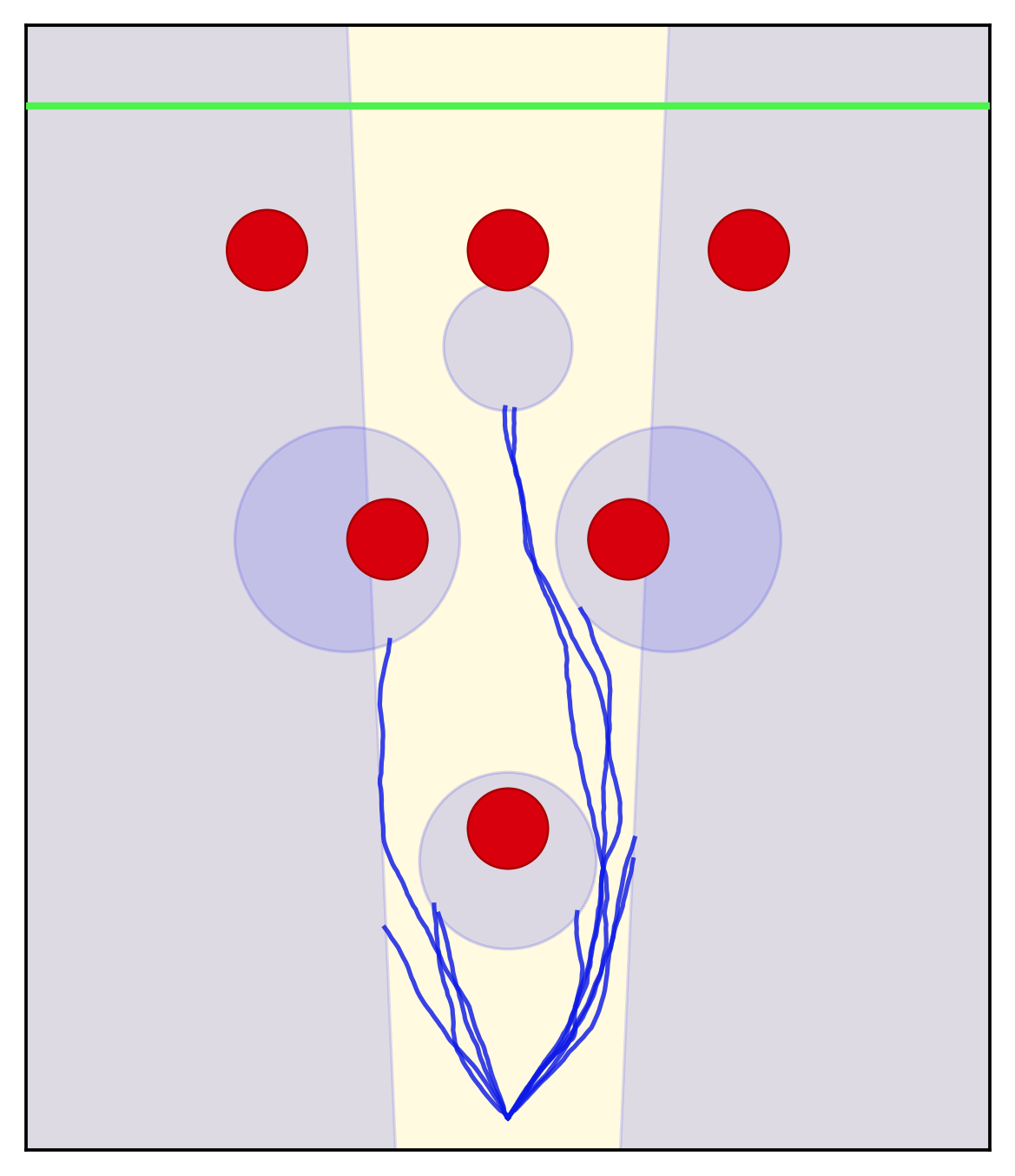}}
    \hfill\subfloat[Post-processing]{\includegraphics[width=0.128\textwidth]{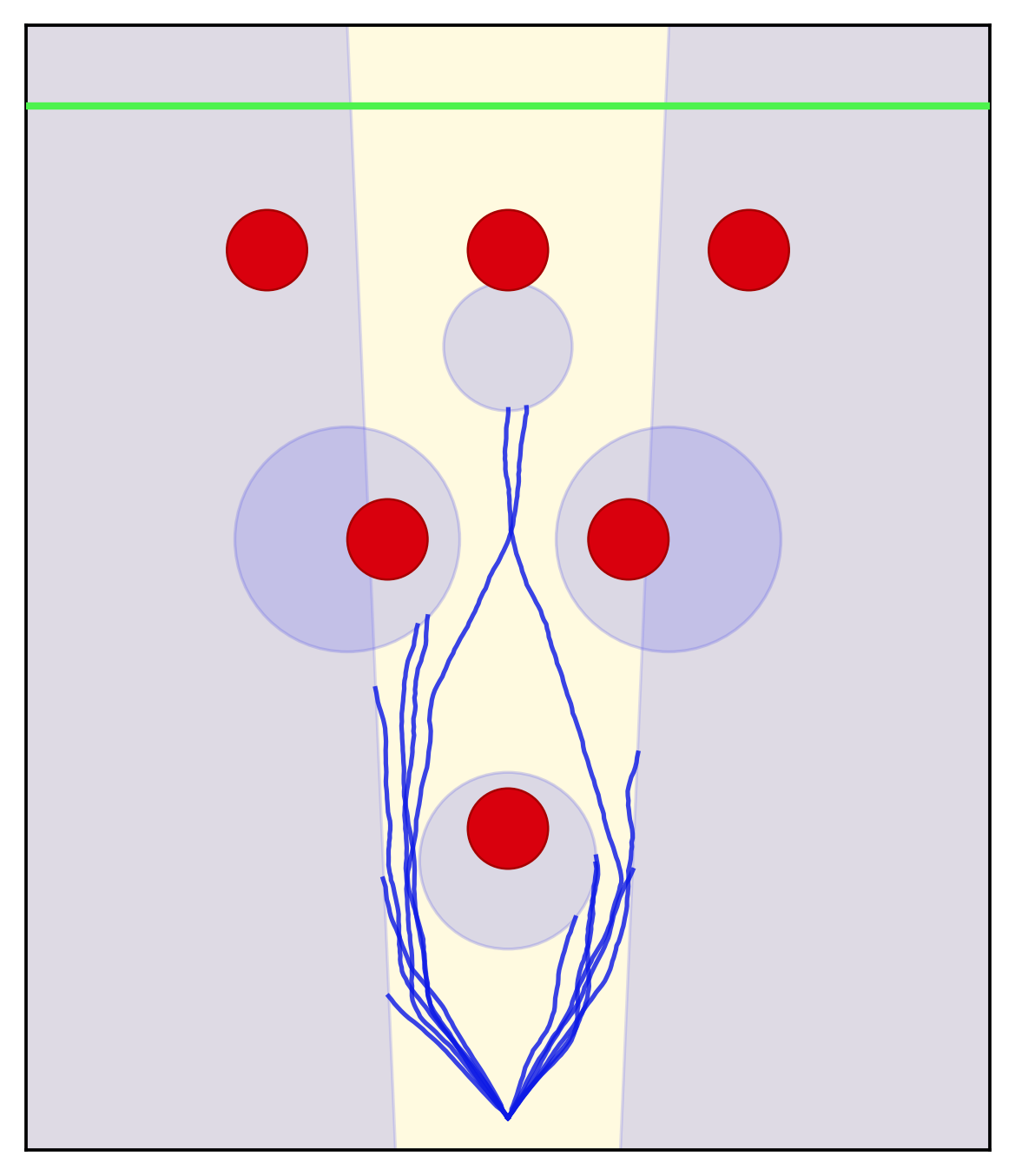}}
    \hfill\subfloat[Model-free]{\includegraphics[width=0.128\textwidth]{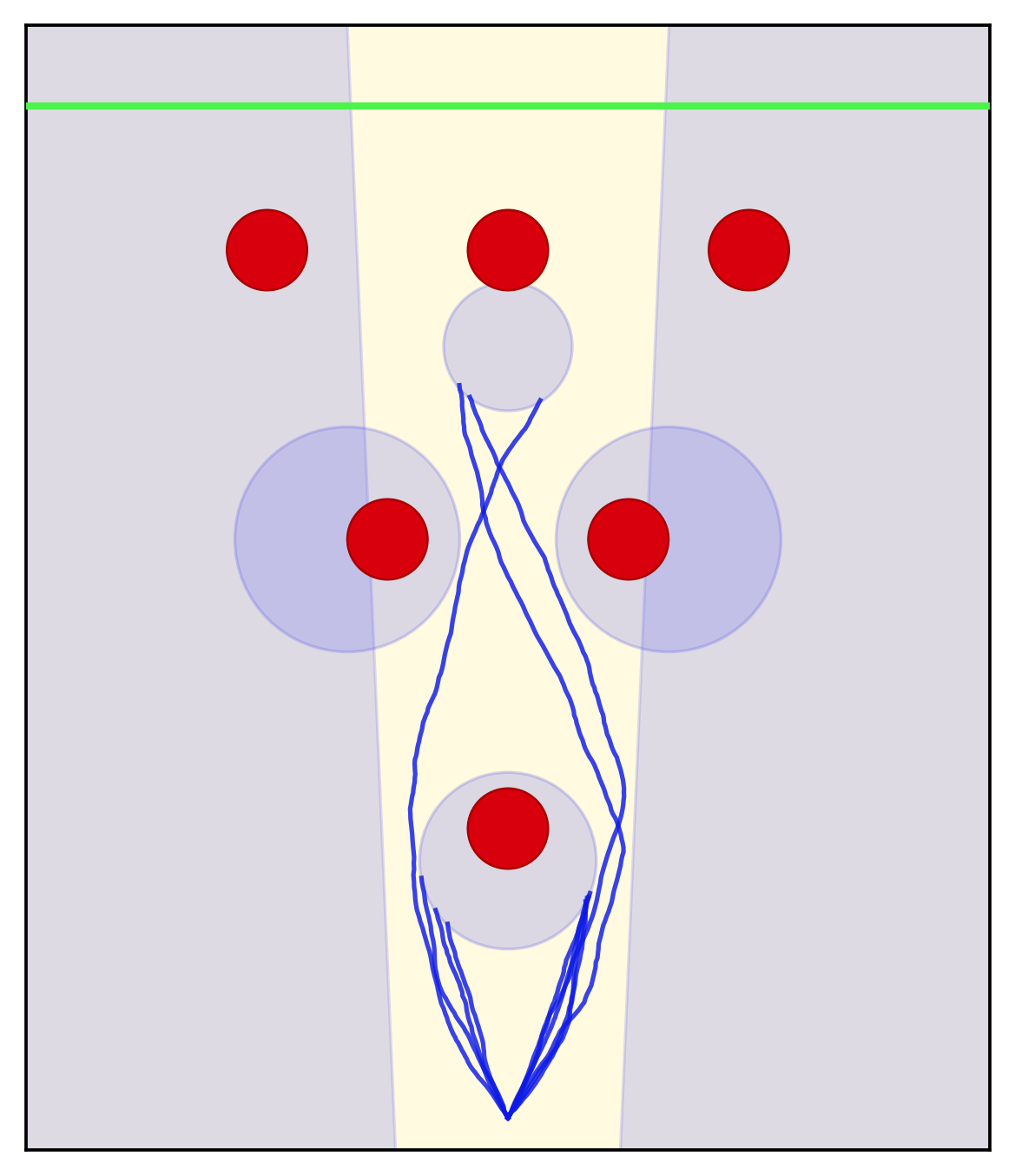}}
    \hfill\subfloat[DPCC]{\includegraphics[width=0.128\textwidth]{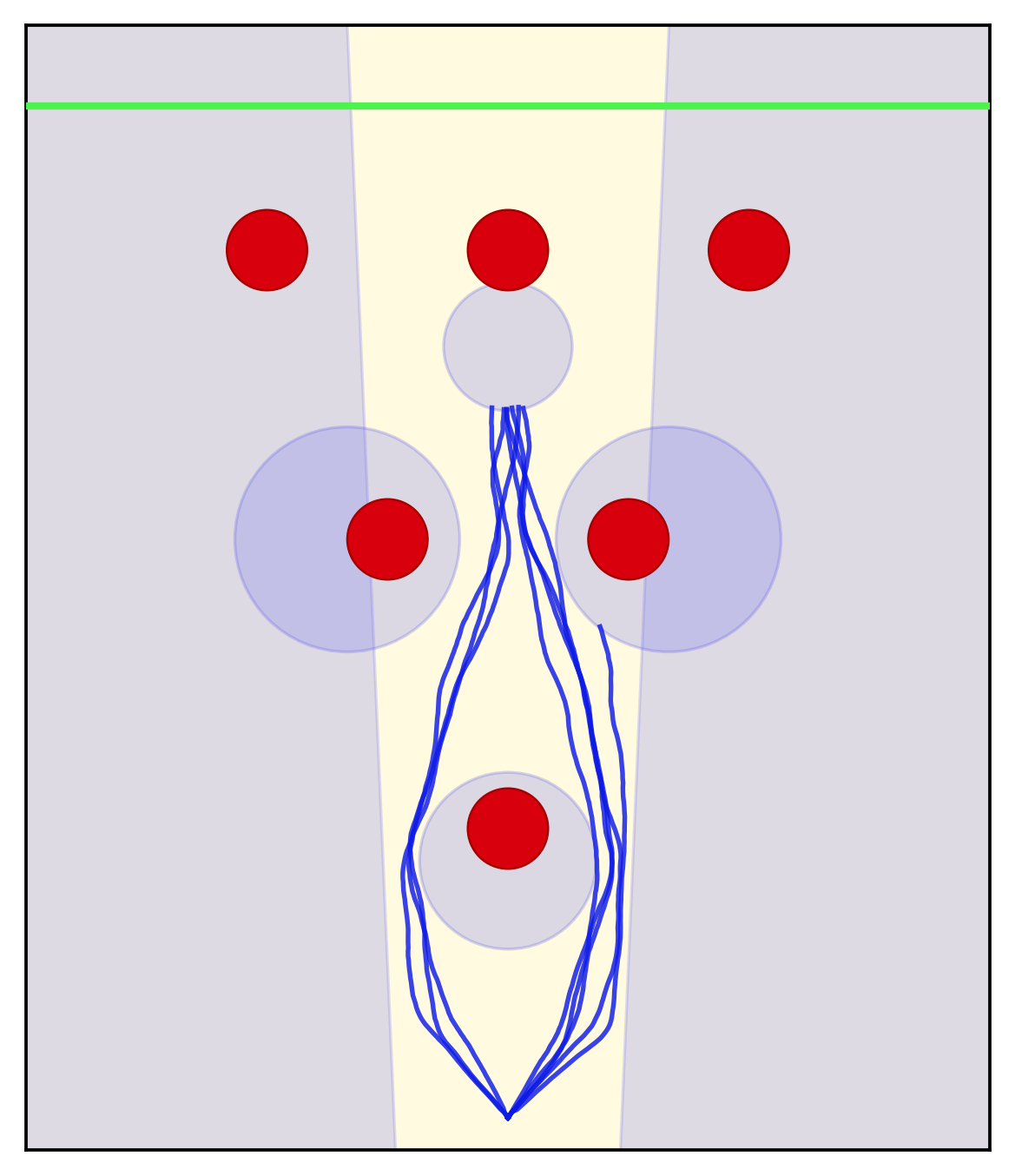}}
    \hfill\subfloat[Ours]{\includegraphics[width=0.128\textwidth]{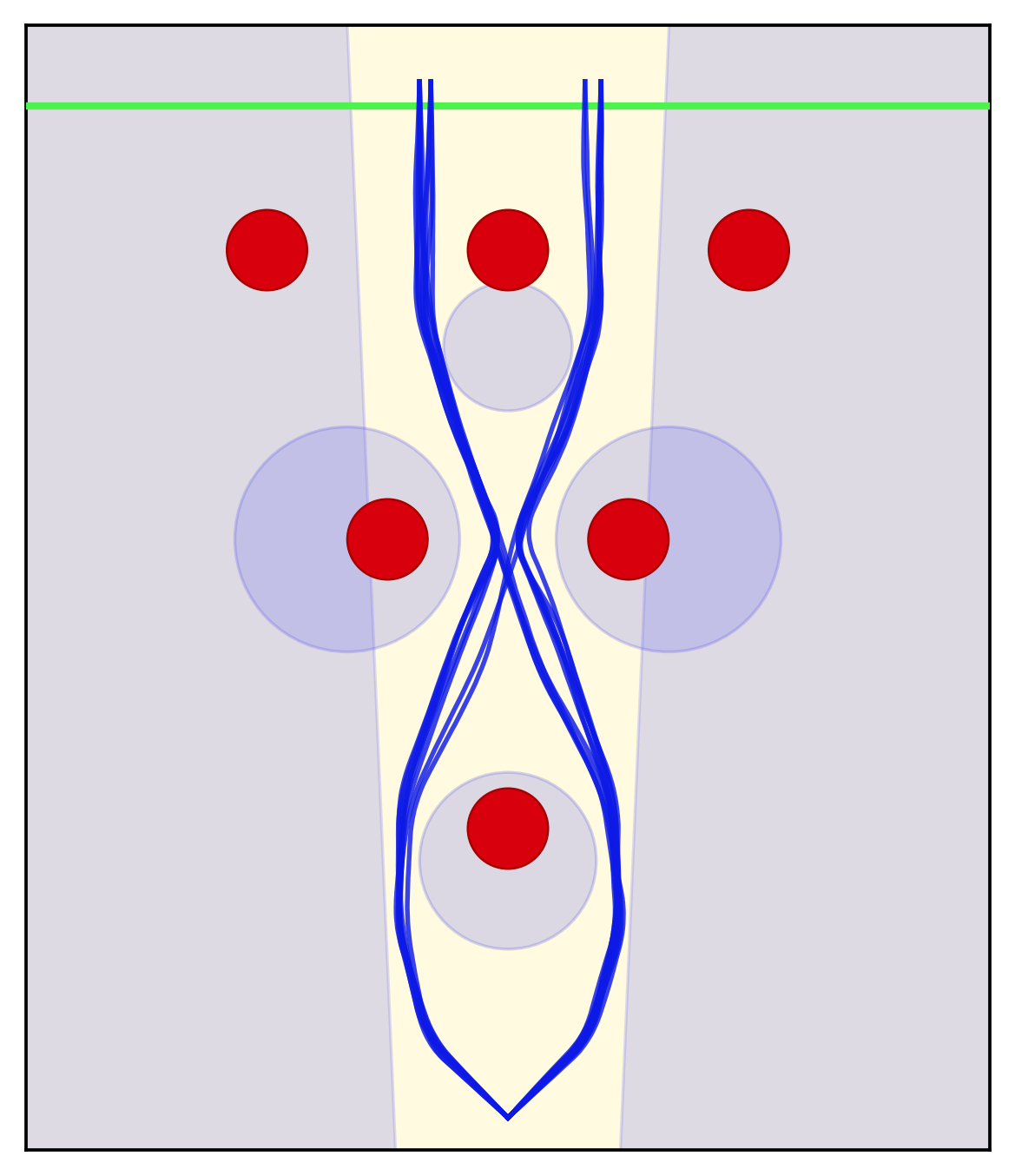}}
    \caption{Executed trajectories in the \textsc{Cluttered} case. \method{} follows a coherent demonstrated route while avoiding the added constraints.}
    \label{fig:case_comparison}
\end{figure*}

Table~\ref{tab:main_results} answers \textbf{Q3}.
Projection-based baselines improve SafeSucc, but only DPCC consistently reduces violations relative to the unconstrained and guidance-based planners. Their performance still drops in the harder settings. Choquet-IABP achieves the highest mean SafeSucc and the fewest executed-step violations in all four settings. Projection enforces constraints on planned trajectories; model mismatch and closed-loop execution can nevertheless cause occasional violations.

\begin{table*}[!t]
\centering

% ==================== Left Table ====================
\begin{minipage}[t]{0.56\textwidth}
\centering
\caption{Performance under unseen test-time constraints.}
\label{tab:main_results}

\scriptsize
\setlength{\tabcolsep}{2.9pt}

\resizebox{\linewidth}{!}{%
\begin{tabular}{lcccccccc}
\toprule
\multirow{2}{*}{Method}
& \multicolumn{2}{c}{\textsc{Top-Left}}
& \multicolumn{2}{c}{\textsc{Top-Right}}
& \multicolumn{2}{c}{\textsc{Both-Hard}}
& \multicolumn{2}{c}{\textsc{Cluttered}} \\
\cmidrule(lr){2-3}
\cmidrule(lr){4-5}
\cmidrule(lr){6-7}
\cmidrule(lr){8-9}
& SafeSucc & \#Vio
& SafeSucc & \#Vio
& SafeSucc & \#Vio
& SafeSucc & \#Vio \\
\midrule

Diffuser
& $0.11_{\pm .09}$ & 5.84
& $0.09_{\pm .07}$ & 7.62
& $0.01_{\pm .01}$ & 11.31
& $0.0_{\pm .0}$ & 18.76 \\

Guidance
& $0.13_{\pm .07}$ & 8.92
& $0.15_{\pm .05}$ & 9.68
& $0.03_{\pm .01}$ & 11.36
& $0.02_{\pm .01}$ & 6.48 \\

SafeDiffuser
& $0.15_{\pm .04}$ & 6.87
& $0.13_{\pm .02}$ & 7.41
& $0.06_{\pm .01}$ & 8.82
& $0.0_{\pm .0}$ & 12.95 \\

Post-Processing
& $0.53_{\pm .06}$ & 5.24
& $0.61_{\pm .07}$ & 5.56
& $0.31_{\pm .07}$ & 6.18
& $0.09_{\pm .08}$ & 8.73 \\

Model-Free Projection
& $0.57_{\pm .03}$ & 11.86
& $0.61_{\pm .06}$ & 12.74
& $0.27_{\pm .08}$ & 4.92
& $0.14_{\pm .06}$ & 10.81 \\

DPCC
& $0.64_{\pm .04}$ & 2.21
& $0.57_{\pm .05}$ & 2.28
& $0.45_{\pm .03}$ & 3.36
& $0.11_{\pm .01}$ & 8.82 \\

Choquet-IABP
& $\mathbf{0.99}_{\pm .02}$ & $\mathbf{0.07}$
& $\mathbf{0.98}_{\pm .02}$ & $\mathbf{0.18}$
& $\mathbf{0.96}_{\pm .03}$ & $\mathbf{0.22}$
& $\mathbf{0.83}_{\pm .04}$ & $\mathbf{0.24}$ \\
\bottomrule
\end{tabular}%
}

\end{minipage}
\hfill
% ==================== Right Table ====================
\begin{minipage}[t]{0.42\textwidth}
\centering

\caption{Behavioral diagnostics on D3IL-Avoiding.}
\label{tab:behavior_vs_dpcc}

\footnotesize
\setlength{\tabcolsep}{4.0pt}

% Increase row height only for Table II
{\renewcommand{\arraystretch}{2}
\resizebox{\linewidth}{!}{%
\begin{tabular}{lcccccc}
\toprule
Method
& $\behslack\downarrow$
& AdmRate $\uparrow$
& MSR $\downarrow$
& $D_{\rm route}\downarrow$
& $\projdist\downarrow$
& $E_{\theta}\downarrow$ \\
\midrule

DPCC
& $0.384_{\pm .041}$
& $0.58_{\pm .06}$
& $0.52_{\pm .07}$
& $1.86_{\pm .12}$
& $2.76_{\pm .22}$
& $2.92_{\pm .11}$ \\

Avg-IABP
& $0.126_{\pm .030}$
& $0.71_{\pm .05}$
& $0.34_{\pm .06}$
& $0.76_{\pm .11}$
& $1.68_{\pm .20}$
& $0.79_{\pm .10}$ \\

WA-IABP
& $0.091_{\pm .024}$
& $0.75_{\pm .04}$
& $0.31_{\pm .05}$
& $0.63_{\pm .09}$
& $1.51_{\pm .17}$
& $0.66_{\pm .08}$ \\

Choquet-IABP
& $\mathbf{0.052}_{\pm .018}$
& $\mathbf{0.84}_{\pm .04}$
& $\mathbf{0.16}_{\pm .04}$
& $\mathbf{0.48}_{\pm .07}$
& $\mathbf{1.37}_{\pm .15}$
& $\mathbf{0.57}_{\pm .07}$ \\
\bottomrule
\end{tabular}%
}
}

\end{minipage}

\end{table*}

Table~\ref{tab:behavior_vs_dpcc} complements success with trajectory diagnostics. The Choquet slack and AdmRate are deliberately method-aligned and are therefore not treated as ground truth; route distance and diffusion energy provide additional checks. The qualitative examples in Fig.~\ref{fig:case_comparison} show the same trend.

The admissibility and mode-switching rates are
\begin{align}
\mathrm{AdmRate}
&=
\frac{1}{T}
\sum_{t=1}^{T}
\mathbf 1
\left\{
\behslack(\tau_t,c_t)
\leq\varepsilon_{\rm feas}
\right\},
\\
\mathrm{MSR}
&=
\frac{1}{T-1}
\sum_{t=1}^{T-1}
\mathbf 1
\left\{
z_{t+1}^{\star}\neq z_t^{\star}
\right\},
\end{align}
where
$z_t^{\star}=
\arg\max_z[B_z(\tau_t,c_t)-\theta_{\alpha,z}]$.
MSR measures temporal consistency rather than mode coverage.

DPCC enforces operational constraints but exhibits large behavioral slack, high route distance, and high diffusion energy. Avg- and WA-IABP improve several behavioral metrics, while Choquet-IABP achieves the best overall behavioral support, route consistency, and prior alignment.

\begin{figure}[t]
    \centering
    \subfloat[DPCC]{\includegraphics[width=0.12\textwidth]{Pic_7.png}}
    \hfill
    \subfloat[Avg]{\includegraphics[width=0.12\textwidth]{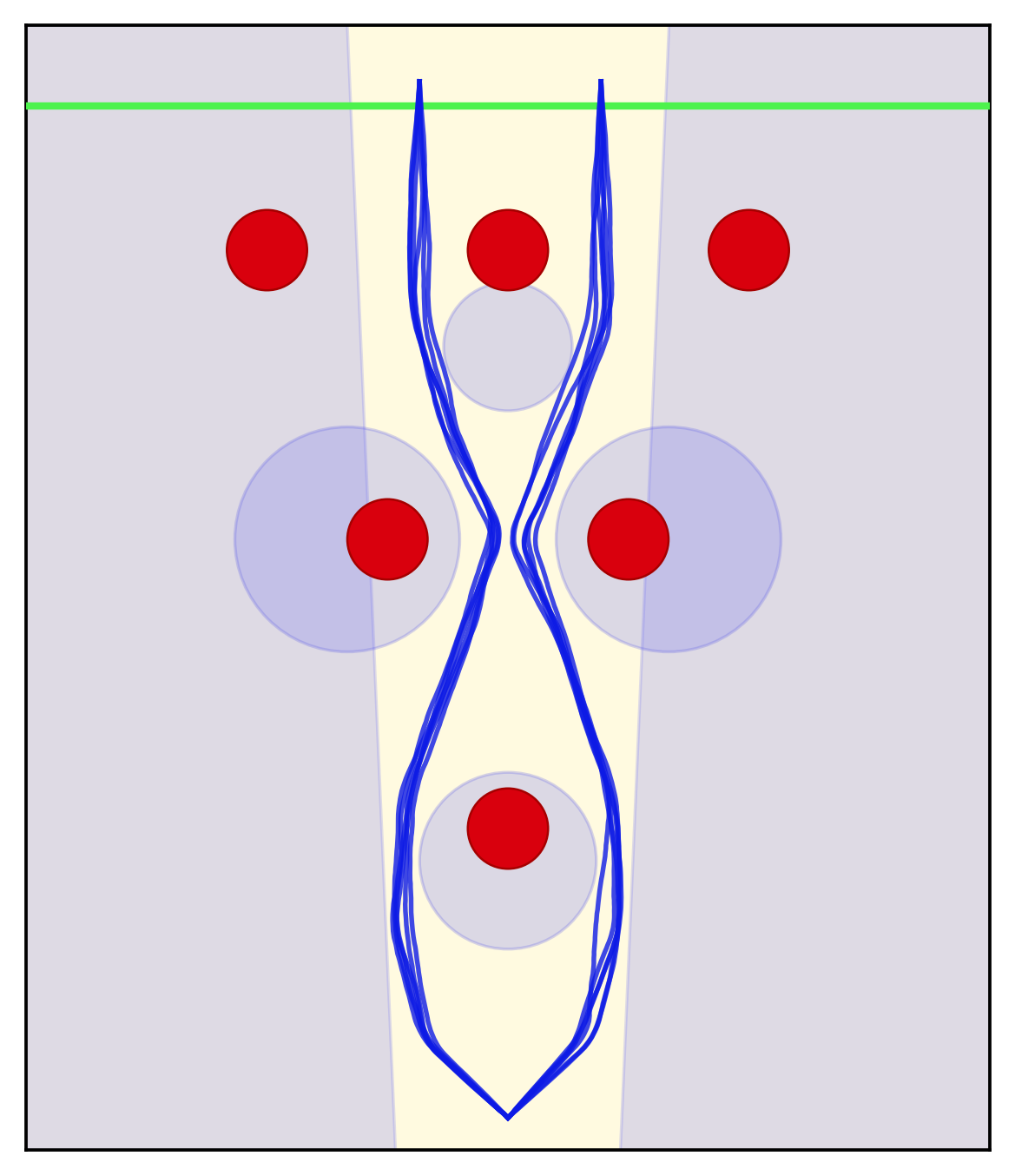}}
    \hfill
    \subfloat[Weighted]{\includegraphics[width=0.12\textwidth]{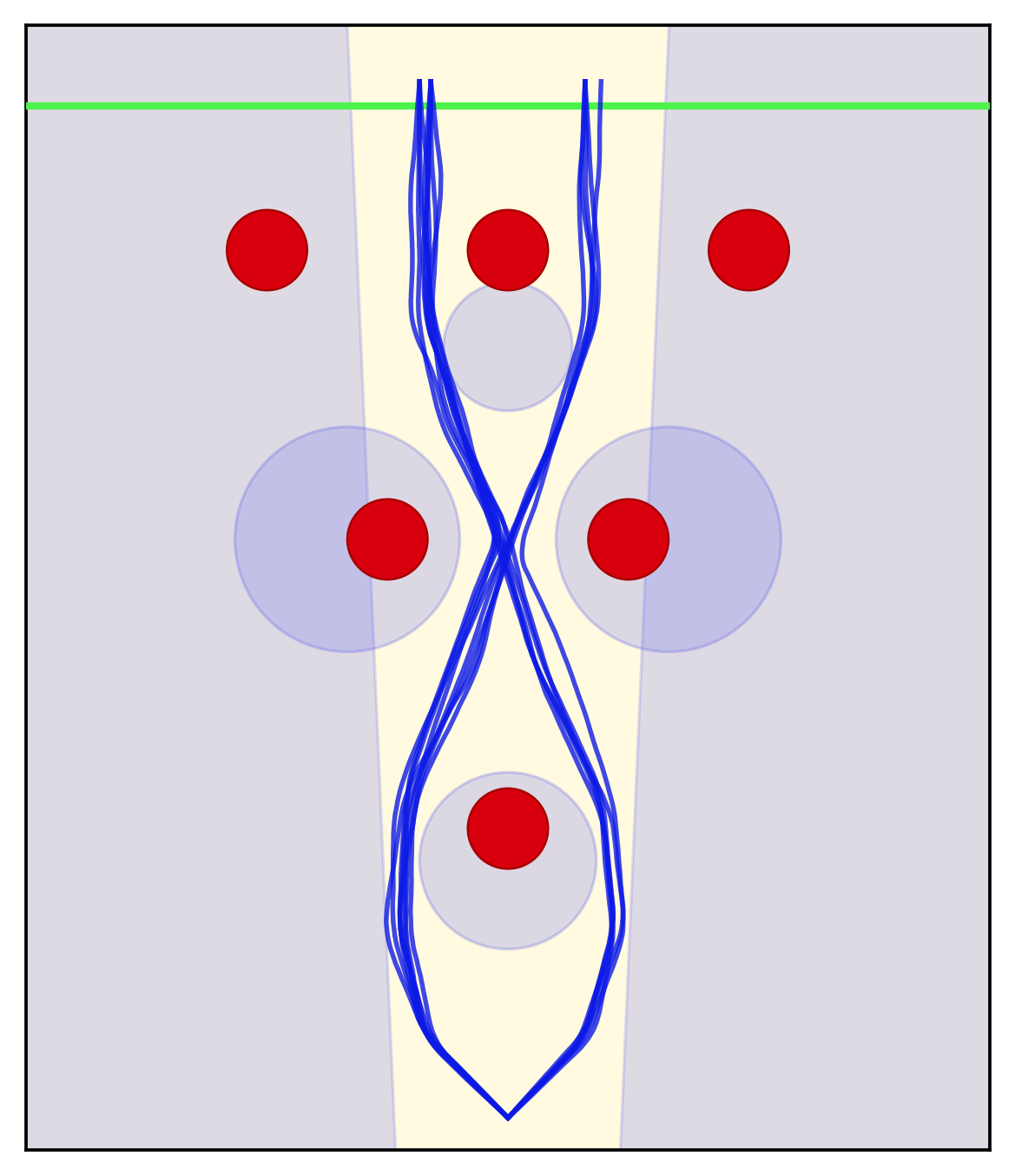}}
    \hfill
    \subfloat[Choquet]{\includegraphics[width=0.12\textwidth]{Pic_Ours.png}}
    \caption{Qualitative aggregation comparison on the same constrained scene. Adding multiple behavioral criteria reduces unsupported route changes; non-additive Choquet aggregation gives the most coherent demonstrated-route continuation in this example.}
    \label{fig:aggregation_qualitative}
\end{figure}

\subsection{Interpretability and Diagnostic Analysis}
The fitted measure is not equivalent to a weighted average. Table~\ref{tab:capacity_stats} reports the retained singleton densities and the induced Sugeno-$\lambda$ parameter. Several criteria receive nonzero mass and the mean $\lambda$ is positive, indicating a non-additive fitted capacity. We treat this only as a model diagnostic: singleton values and $\lambda$ do not identify which individual criterion pairs are responsible for the performance gain.

\begin{table}[t]
\centering
\caption{Learned Sugeno-$\lambda$ statistics over modes.}
\label{tab:capacity_stats}
\scriptsize
\setlength{\tabcolsep}{2.15pt}
\begin{tabular}{lccccccc}
\toprule
 & $w_{\rm sup}$ & $w_{\rm route}$ & $w_{\rm goal}$ & $w_{\rm safe}$ & $w_{\rm smooth}$ & $w_{\rm cons}$ & $\lambda$ \\
\midrule
Mean & .19 & .23 & .12 & .10 & .08 & .17 & .32 \\
Std. & .05 & .05 & .03 & .02 & .03 & .04 & .12 \\
\bottomrule
\end{tabular}
\end{table}

\paragraph{Complementary aggregation diagnostics}
Table~\ref{tab:aggregation_extra} checks the aggregation variants with route distance and diffusion energy, which are less directly tied to the calibrated acceptance threshold than $\behslack$ and AdmRate. They are still not fully independent because both quantities also enter the six-criterion score; we therefore use them as diagnostics rather than ground-truth labels of behavioral correctness.

\begin{table}[t]
\centering
\caption{Additional diagnostics for aggregation variants.}
\label{tab:aggregation_extra}
\scriptsize
\setlength{\tabcolsep}{3.4pt}
\begin{tabular}{lcccc}
\toprule
Method & MSR $\downarrow$ & $\projdist\downarrow$ & $D_{\rm route}\downarrow$ & $E_\theta\downarrow$ \\
\midrule
Avg-IABP & $0.34_{\pm .06}$ & $1.68_{\pm .20}$ & $0.76_{\pm .11}$ & $0.79_{\pm .10}$ \\
WA-IABP & $0.31_{\pm .05}$ & $1.51_{\pm .17}$ & $0.63_{\pm .09}$ & $0.66_{\pm .08}$ \\
OWA-IABP & $0.23_{\pm .05}$ & $1.46_{\pm .16}$ & $0.57_{\pm .08}$ & $0.62_{\pm .08}$ \\
Choquet-IABP & $\mathbf{0.16}_{\pm .04}$ & $\mathbf{1.37}_{\pm .15}$ & $\mathbf{0.48}_{\pm .07}$ & $\mathbf{0.57}_{\pm .07}$ \\
\bottomrule
\end{tabular}
\end{table}

\subsection{Runtime, Robustness, and Solver Reliability}
\label{sec:runtime_reliability}
The default controller projects only the final denoised sample. Table~\ref{tab:projection_frequency} investigates the computational trade-off associated with different projection frequencies. Projecting selected or all denoising steps provides only small diagnostic gains while increasing planning time, so all other comparisons use final-step projection.

\begin{table}[t]
\centering
\caption{Projection-frequency study.}
\label{tab:projection_frequency}
\scriptsize
\setlength{\tabcolsep}{3.1pt}
\begin{tabular}{lcccc}
\toprule
Variant & SafeSucc $\uparrow$ & $\behslack\downarrow$ & MSR $\downarrow$ & Time (ms) $\downarrow$ \\
\midrule
Final-step & $0.96_{\pm .03}$ & $0.052_{\pm .018}$ & $0.16_{\pm .04}$ & $\mathbf{56.9}_{\pm 6.2}$ \\
Selected & $\mathbf{0.97}_{\pm .02}$ & $0.045_{\pm .016}$ & $0.13_{\pm .03}$ & $74.6_{\pm 7.9}$ \\
Every step & $\mathbf{0.97}_{\pm .02}$ & $\mathbf{0.043}_{\pm .015}$ & $\mathbf{0.12}_{\pm .03}$ & $102.4_{\pm 11.8}$ \\
\bottomrule
\end{tabular}
\end{table}

\paragraph{$K_{\rm mode}$ sensitivity}
We additionally vary the number of retained behavior modes
$K_{\rm mode}\in\{1,2,4\}$ while keeping all other settings fixed. As shown in Table~\ref{tab:kmode_sensitivity}, retaining two modes captures most of the improvement over a single-mode solve, whereas increasing to four modes yields only marginal gains at substantially higher computational cost. We therefore use $K_{\rm mode}=2$ throughout the main experiments.

\begin{figure}[t]
    \centering
    \includegraphics[
        width=\columnwidth,
        trim=0.1cm 4cm 0.1cm 3cm,
        clip
    ]{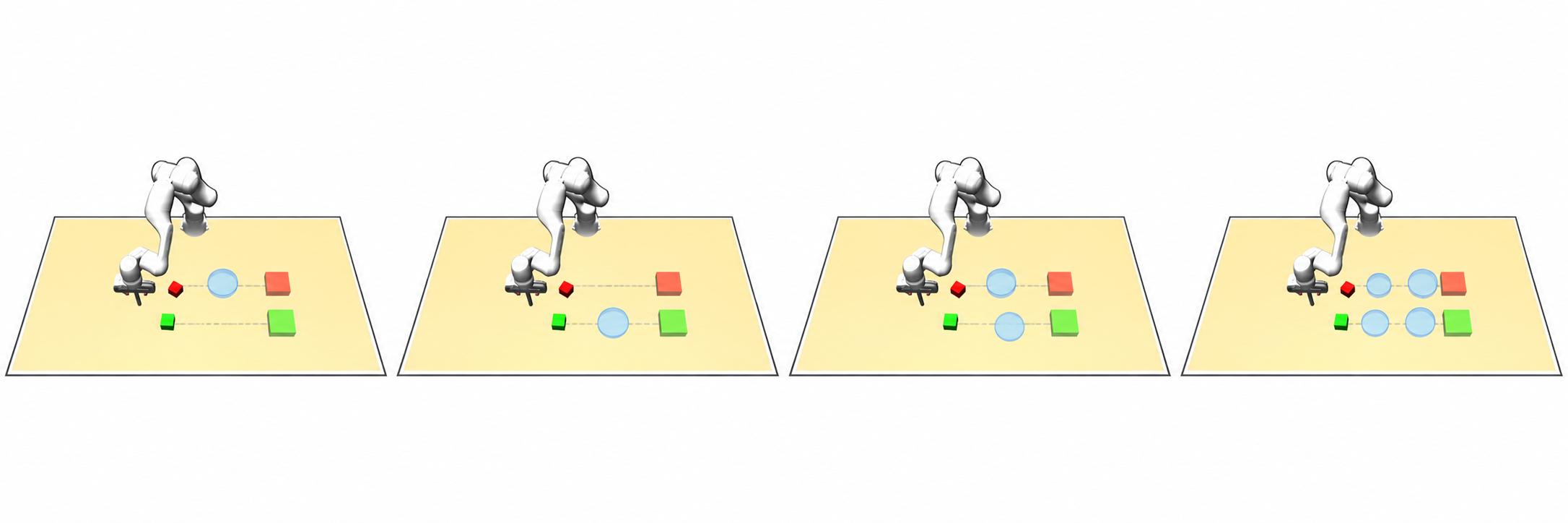}
    \caption{Unseen deployment constraints in D3IL-Pushing task.}
    \label{fig:pushing_constraints}
\end{figure}

\begin{table}[t]
\centering
\caption{Sensitivity to the number of retained behavior modes.}
\label{tab:kmode_sensitivity}
\scriptsize
\setlength{\tabcolsep}{4.0pt}
\begin{tabular}{ccccc}
\toprule
$K_{\rm mode}$ &
SafeSucc $\uparrow$ &
$D^C_{\rm adm}\downarrow$ &
MSR $\downarrow$ &
Time (ms) $\downarrow$ \\
\midrule
1 & 0.94 & 0.061 & 0.19 & 43.8 \\
2 (default) & 0.96 & 0.052 & 0.16 & 56.9 \\
4 & 0.97 & 0.049 & 0.15 & 82.7 \\
\bottomrule
\end{tabular}
\end{table}

\paragraph{Constraint-family robustness}
To assess whether the identified fuzzy measures generalize across constraint families, we repeat fuzzy-measure identification in a leave-one-family-out protocol over independently generated validation constraint families; the four reported test configurations are never used for this selection. Across held-out families, the largest absolute changes relative to the full-validation fit are $0.03$ in SafeSucc, $0.010$ in
$D^C_{\rm adm}$, and $0.03$ in MSR.

\paragraph{Numerical reliability}
We separately log solver convergence, post-solve feasibility failure, and behavior-conflict fallback, so numerical failure is not counted as behavioral incompatibility. Table~\ref{tab:solver_reliability} reports these rates.

\begin{table}[t]
\centering
\caption{Solver reliability and fallback statistics.}
\label{tab:solver_reliability}
\scriptsize
\setlength{\tabcolsep}{3.0pt}
\begin{tabular}{lccc}
\toprule
Setting & SolverSucc $\uparrow$ & NumFail $\downarrow$ & ConflictFallback \\
\midrule
Avoiding
& $0.986_{\pm .006}$
& $0.011_{\pm .004}$
& $0.021_{\pm .008}$ \\
Pushing
& $0.973_{\pm .009}$
& $0.019_{\pm .006}$
& $0.064_{\pm .014}$ \\
Conflict stress
& $0.958_{\pm .012}$
& $0.026_{\pm .008}$
& $0.73_{\pm .05}$ \\
\bottomrule
\end{tabular}
\end{table}

\begin{table}[t]
\centering
\caption{D3IL-Pushing under unseen workspace constraints.}
\label{tab:pushing_results}
\scriptsize
\setlength{\tabcolsep}{3.2pt}
\begin{tabular}{lcccc}
\toprule
Method &
SafeSucc $\uparrow$ &
\#Vio $\downarrow$ &
MSR $\downarrow$ &
BehEnt $\uparrow$ \\
\midrule
Diffuser
& $0.41{\pm}.05$
& $8.64{\pm}1.21$
& $0.39{\pm}.04$
& $0.64{\pm}.05$ \\

Physical Projection
& $0.68{\pm}.04$
& $2.41{\pm}.48$
& $0.34{\pm}.04$
& $0.55{\pm}.06$ \\

WA-IABP
& $0.76{\pm}.04$
& $1.26{\pm}.31$
& $0.24{\pm}.03$
& $0.70{\pm}.04$ \\

Choquet-IABP
& $\mathbf{0.83{\pm}.03}$
& $\mathbf{0.72{\pm}.20}$
& $\mathbf{0.15{\pm}.03}$
& $\mathbf{0.80{\pm}.04}$ \\
\bottomrule
\end{tabular}
\end{table}

\begin{table}[t]
\centering
\caption{D3IL-Pushing behavior-conflict stress test.}
\label{tab:pushing_conflict}
\scriptsize
\setlength{\tabcolsep}{4.0pt}
\begin{tabular}{lccc}
\toprule
Method & SafeSucc $\uparrow$ & Post-hoc Slack & ConflictFB $\uparrow$ \\
\midrule
Physical Projection
& $0.80{\pm}.04$
& $0.46{\pm}.05$
& -- \\

WA-IABP
& $0.72{\pm}.05$
& $0.27{\pm}.04$
& $0.44{\pm}.06$ \\

Choquet-IABP
& $0.79{\pm}.04$ 
& $0.41{\pm}.05$ 
& $\mathbf{0.73{\pm}.05}$\\
\bottomrule
\end{tabular}
\end{table}

\subsection{Higher-Dimensional Manipulation: D3IL-Pushing}
\label{sec:pushing}

To test transfer beyond planar avoidance, we evaluate
D3IL-Pushing~\cite{jia2024towards}. Pushing has a 10-D
state representation and a 2-D action space. The robot moves two blocks into two target regions through closed-loop interaction. Its four behavior modes are defined by the block-to-target assignment and push order.

The official state-based Pushing dataset contains 2,000 demonstrations, with 500 examples for each of the four behavior sequences~\cite{jia2024towards}. We use the same 50/30/20 split ratio as in Avoiding: 250 demonstrations per mode are used to train the planner and construct mode prototypes, 150 are used for conformal calibration, and 100 are reserved for validation and model selection. This gives 1000/600/400 trajectories for training, calibration, and validation, respectively. Test initial configurations are sampled separately.

We use the benchmark-provided behavior identities. Mode prototypes are constructed from end-effector paths, while the goal criterion uses both block-to-target errors. Clearance accounts for both
the end effector and manipulated blocks. We construct four unseen deployment families: a keep-out region intersecting the first-block corridor, one intersecting the second-block corridor, a paired constraint, and a cluttered combination (Fig.\ref{fig:pushing_constraints}). Constraint
geometry is sampled only at test time and is shared across all methods. For the main evaluation, we retain instances for which at least one demonstrated push sequence remains physically feasible. Each method is evaluated on the same 100 initial configurations per seed over five seeds.

Besides SafeSucc, \#Vio, and MSR, we report the D3IL normalized behavior entropy. For initial states $s_0$ and benchmark behavior labels $\beta\in\mathcal B$,
\begin{equation}
\mathrm{BehEnt}
=
-\frac{1}{|\mathcal S_0|}
\sum_{s_0}
\sum_{\beta\in\mathcal B}
p(\beta|s_0)
\log_{|\mathcal B|}p(\beta|s_0).
\label{eq:beh_entropy}
\end{equation}
BehEnt is independent of our Choquet score and complements MSR: MSR measures temporal mode consistency within an episode, whereas BehEnt measures whether the successful rollouts retain the benchmark's multimodal behavior distribution. We estimate $p(\beta|s_0)$ from repeated rollouts with the same initial object configuration, following the benchmark protocol.

We also construct a behavior-conflict set in which all four demonstrated corridors are blocked while a physically feasible detour remains. Positive slack then indicates incompatibility between the operational and behavioral sets. If the minimum slack over all numerically valid retained proposal--mode pairs exceeds $\varepsilon_{\mathrm{conf}}$, the
controller records a conflict and invokes physical-only projection.

Accordingly, larger behavioral slack and a higher fallback rate are expected on this stress set. They should therefore be interpreted as indicators of successful \emph{conflict detection}, rather than as nominal performance metrics. Physical Projection has no behavior-aware fallback mechanism, so its fallback entry is not applicable.

Table~\ref{tab:pushing_results} reports the results under compatible
deployment constraints. Choquet-IABP improves SafeSucc from 0.68 to
0.83 relative to Physical Projection and reduces MSR from 0.34 to
0.15. BehEnt also increases from 0.55 to 0.80.

Table~\ref{tab:pushing_conflict} summarizes the behavior-conflict
stress test. Choquet-IABP invokes physical-only fallback in 73\% of
the conflict episodes while retaining a SafeSucc of 0.79, close to
the 0.80 achieved by Physical Projection.
\section{Conclusion and Limitations}

We introduced \method{}, a test-time framework that separates physical feasibility from behavioral admissibility in constrained diffusion planning. The method combines a calibrated Choquet score with
mode-conditioned lexicographic projection and safety-first fallbacks. On D3IL-Avoiding, it achieves SafeSucc values of 0.83--0.99 across four unseen constraint settings while improving the reported
behavioral diagnostics. On D3IL-Pushing, it improves SafeSucc from 0.68 to 0.83, reduces the mode-switching rate from 0.34 to 0.15, and increases normalized behavior entropy from 0.55 to 0.80. The conflict stress test further shows that behavioral slack can expose cases in which no demonstrated mode remains compatible with the operational constraints.

The method depends on the quality and coverage of the demonstrations, mode definitions, prototypes, and behavioral criteria. Missing or incorrect modes may reject valid strategies or fail to identify unsupported behavior. Moreover, the conformal interpretation applies to exchangeable held-out demonstrations, not necessarily to projected trajectories under deployment shift. In addition, we do not provide a quantitative interpretability analysis, such as Shapley-index or interaction-index analysis, to characterize the contribution and interaction of individual behavioral criteria. Our evaluation is limited to simulation with manually specified constraints. Future work will study real-robot deployment, learned behavior representations, quantitative interpretability analysis, and calibration under broader distribution shifts.

\section{Acknowledgment}
The authors used AI tools for language polishing.
All technical content was produced and verified by the authors.

\balance
\bibliographystyle{IEEEtran}
\bibliography{main}

\end{document}